# Resolvent-memory learning for neural operators

Zhizhong Zhang[1,2,3,*], Xianan Zhu[1,2,3], Fenglin Zhu[1,2,3], Zhiteng Chen[1,2,3], Yue Zhang[1,2,*], Yuze Xie[1,2], Maotong Cui[1,2], Yu Sun[1,2], Peng Wang[1,2,*], and Weisheng Zhao[1,2,*]

[1]Fert Beijing Institute, School of Integrated Circuit Science and Engineering, Beihang University, Beijing 100191, China.

[2]State Key Laboratory of Spintronics, Hangzhou International Innovation Institute, Beihang University, Hangzhou 311115, China.

[3]These authors contributed equally to this work.

[*]Authors to whom correspondence should be addressed: zhangzhizhong@buaa.edu.cn, wang.peng@buaa.edu.cn, weisheng.zhao@buaa.edu.cn, yz@buaa.edu.cn.

## Abstract

Neural operators accelerate scientific simulation, yet heterogeneous coefficients, long-horizon prediction and unseen dynamical regimes challenge reliability because solution-map fitting leaves the generating response structure implicit. We introduce resolvent-memory learning (RML), which turns learned spatial generators into an explicit response mechanism for memory-dependent field evolution. Resolvent residuals drive memory, whose output determines field increments. For RML’s relaxation memory, one sufficient constraint links residual amplification to memory dissipation, bounding coupled storage across admissible generators in a shared metric at fixed context. This formulation retains learnable timescales while accommodating multiple neural-operator backbones. In simulated and experimental benchmarks, RML reduces large-error Darcy-flow cases and long-horizon fluid-solid interaction prediction errors by at least 50% versus each metric’s best baseline. Trained on coherent advection, RML predicts turbulent Navier-Stokes flow with relative $L^2$-errors below 2% beyond training parameter ranges without retraining. These results establish resolvent-memory feedback as a design principle for accurate and generalizable neural operators.

## Introduction

High-fidelity simulation is a central tool for scientific discovery and engineering design. Once a physical model has been specified, prediction is often reduced to solving operator equations such as ordinary differential equations, partial differential equations (PDEs), integral equations and integro-differential systems [1]. Representative instances include Darcy-type equations in environmental and subsurface flow, coupled fluid-solid interaction (FSI) equations governing interfacial momentum transfer and solid deformation, and Navier-Stokes or multi-material flow models in aerodynamics and continuum mechanics. The equations can be compact, but high-fidelity prediction is obtained only after discretizing the physical domain, time interval and, when present, coupled fields into many degrees of freedom [1]. Accurate simulation often requires fine meshes, small time steps and repeated solution of large sparse systems, making high-fidelity prediction a stringent test of both computational efficiency and learned operator reliability [2,3].

Neural operators have emerged to reduce this cost by learning maps between function spaces [3,4]. DeepONet and Fourier neural operators (FNO) have shown that explicit operators, solution operators and PDE-induced maps can be learned from data [5,6]. Subsequent work has improved their accuracy, scalability and applicability [7-19] through physics-informed objectives, geometric information and alternative representations [7,14-16,20]. As target problems become more demanding, however, performance on observed input-output pairs is no longer sufficient to establish whether a learned operator can support reliable physical evolution [2, 21-26].

This limitation is most acute in stiff, high-contrast, multiscale and multi-material regimes, where heterogeneous coefficients, interfaces and coupled fields produce sharp responses and separated scales [27-34]. The challenge is not merely to approximate a complex map, but to learn an evolution consistent with its spatial dissipation, temporal response and boundary semantics. Existing structured methods address this challenge by constraining the processes that generate predictions. The Laplace neural operator (LNO) learns pole-residue representations, EDE-DeepONet couples operator representations to energy-dissipative evolution, and SGNO learns constrained spectral generators [35-37]. However, these operator formulations do not establish how spatial interactions and temporal memory can be learned together while retaining a dissipation law for the evolution they jointly generate. Memory carries earlier spatial responses into subsequent field updates, but even a dissipative spatial response and individually decaying memory modes can combine to overcorrect the field. A dissipation balance must therefore account for the complete feedback between the spatial response, the memory state and the field update. The central design problem is to preserve this balance while keeping both spatial structure and memory timescales available to learning.

Here we introduce resolvent-memory learning (RML), which turns learned spatial generators into memory-dependent field evolution. A learned positive metric and dissipative spatial operator define a context-dependent resolvent on boundary-compatible states. The resolvent produces a provisional field, and the difference between the current and provisional fields drives temporal memory. The memory output determines the field increment, and the updated field supplies the next resolvent input. Training acts on this coupled response realization, adjusting the spatial factors and memory response from which the predicted solution maps are generated.

The resolvent converts spatial generators with different spectra into residual operators with a common gain bound. For each admissible spatial realization at fixed context, this gain is at most one in the learned metric. Linking the residual gain to memory dissipation yields a storage estimate for the complete field-memory update, including the contribution of applied forcing. For RML’s relaxation memory, represented by a positive mixture of decaying modes, a single scalar bound on memory gain is sufficient across this spatial family. The same sufficient constraint therefore accommodates changes in the learned spatial factors, memory weights and decay times. Under the stated conditions comparing successive storage functions, the estimate extends to state-conditioned rollouts.

We evaluate RML across numerical simulations and experimental data involving Darcy flow with high-contrast coefficients, FSI dynamics and multi-material Navier-Stokes flow. In Darcy flow, the fraction of test cases with relative $L^2$ error at or above 0.032 falls from 55.5% for the wavelet neural operator (WNO) [38] to 10.8% for RML. Using experimental FSI data, we evaluate sustained dynamic prediction across 120 paired rollout windows extending to 200 ms, with a mean terminal relative fluid-energy error of 0.03 compared with 0.08 for WNO. Trained on coherent advection, RML predicts three held-out Navier-Stokes regimes without retraining, including turbulent flow beyond the training parameter range with relative $L^2$-errors below 2%. We also incorporate representations from FNO, LNO and the physics-informed neural operator (PINO) into RML, yielding RML-FNO, RML-LNO and RML-PINO. In our tests, these variants improve on their parent operators, demonstrating reuse of RML’s spatial generator-resolvent construction across backbones. Together, the analysis and experiments establish resolvent-memory feedback as a design principle for accurate and generalizable neural operators.

## Results

### The resolvent-memory learning framework

RML uses the resolvent residual to couple a learned spatial response to relaxation memory, whose readout updates the field (Fig. 1a). The physical context $c$ specifies the spatial distribution of parameters and boundary conditions. Learned factors conditioned on this context assemble a positive-definite metric $M(c) \succ 0$ to measure field changes and a symmetric positive-semidefinite spatial operator $L(c) \succcurlyeq 0$ to describe spatial dissipation. For a step size $h > 0$ and zero forcing, the provisional response is $y = J_h u_n$, where $J_h = (M + hL)^{-1}M$. The orange segments show the residual $r_n = u_n - y$ at matching spatial coordinates. This residual drives all memory modes. With fixed retention factors $a_j \in [0,1)$ and zero initial memory, each mode $q_{j,n+1}$ sums the current and earlier residuals, weighting the residual at lag $k$ by $(1 - a_j){a_j}^k$. A slice through the memory surfaces at a fixed lag compares how the modes retain the same past residual. A readout with nonnegative weights gives $d_n = \sum_j \gamma_j q_{j,n+1}$, followed by the field update $u_{n+1} = u_n - d_n$. The updated field and memory states are carried into the next step.

Because the memory readout directly updates the field, the spatial residual and memory readout gains must be considered together. The spectral map in the upper left of Fig. 1b shows that the structure of $M$ and $L$ maps nonnegative generalized eigenvalues $\lambda$ to eigenvalues $\frac{h\lambda}{1+h\lambda}$ of the residual operator $I - J_h$, giving $\kappa = \|I - J_h\|_M \leq 1$. Thus, spatial operators and their spectra can vary while each admissible realization retains the same gain bound in its own $M$ metric. The normalized exponential modes with nonnegative readout weights form a discrete realization of a real Stieltjes response, with total readout gain $\Gamma = \sum_j \gamma_j$. The bars below show the individual weights $\gamma_j$, which sum to $\Gamma$. These two gains characterize the spatial residual response and memory readout and enter the joint storage estimate.

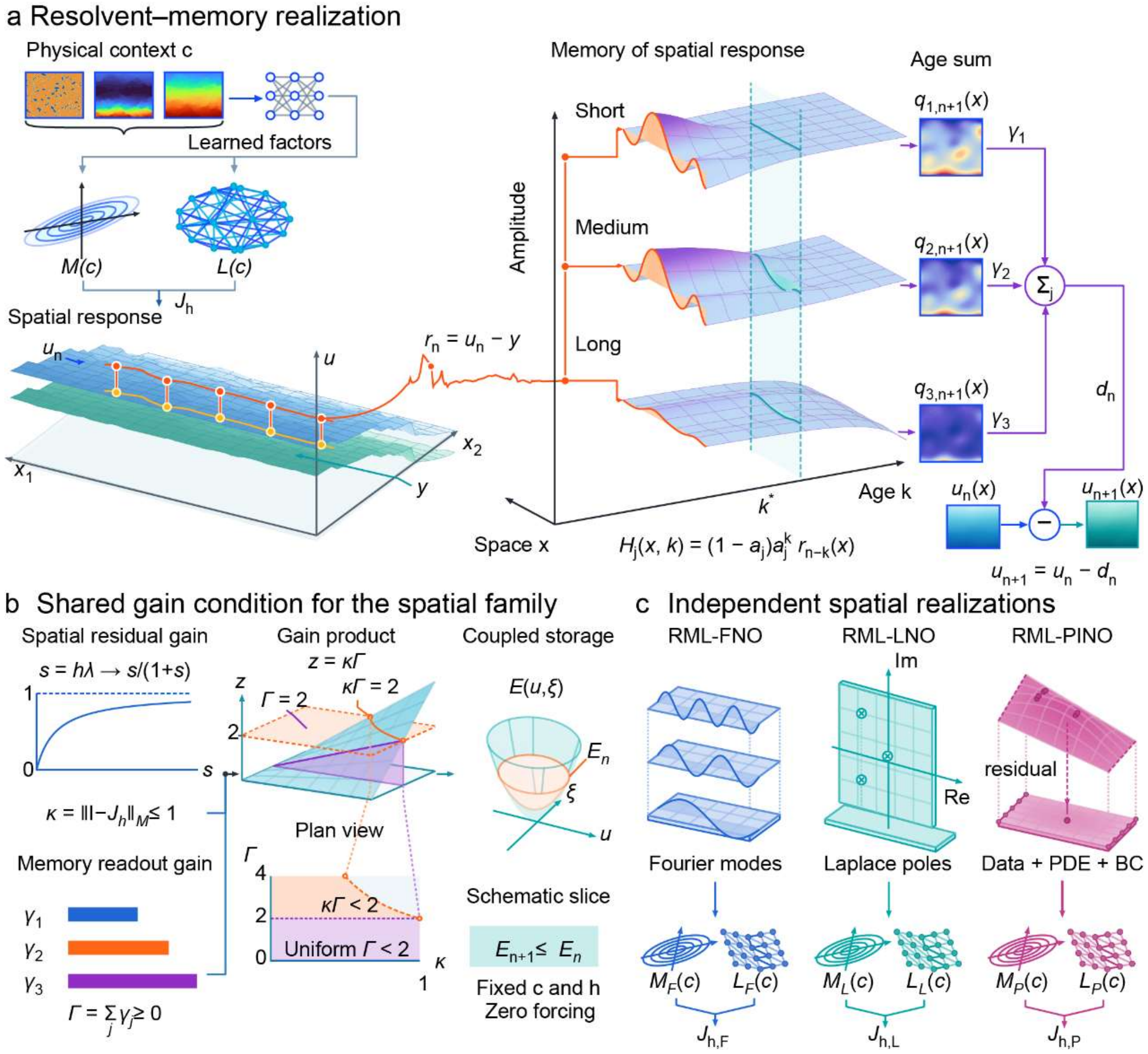

**Fig. 1 | A learned spatial resolvent drives temporal memory and the field update.** **a,** Context $c$ conditions the metric $M$ and spatial operator $L$ defining the resolvent $J_h$. Paired markers indicate $r_n = u_n - y$ between the current field and its unforced response. Memory sheets show $H_j(x, k) = (1 - a_j)a_j^k r_{n-k}(x)$, where $k$ counts steps into the past. For fixed retention factors $0 \leq a_j < 1$ and zero initial memory, age sums give $q_{j,n+1}$. The $k^*$ slice compares the same past residual across modes. Their weighted readout $d_n$ is subtracted from the current field. **b,** The spectral map $s/(1 + s)$, with $s = h\lambda$ for generalized spatial eigenvalues $\lambda$, bounds the residual gain $\kappa$ by one. Bars show nonnegative readout weights $\gamma_j$ summing to $\Gamma$. The surface and plan view show the sufficient region $\kappa\Gamma < 2$ and uniform bound $\Gamma < 2$. The storage slice illustrates non-increasing joint storage in the same metric within each realization, at fixed context and step size under zero forcing. **c,** RML-FNO, RML-LNO and RML-PINO construct independent spatial realizations from their parent representations. Fourier modes and Laplace poles depict FNO and LNO, while data, PDE residuals and boundary conditions depict the parent PINO objective. Each realization has its own learned metric and spatial operator, which define its resolvent.

Within each realization, the residual-correction term in the change in field storage cancels the corresponding supply term in the memory storage inequality, with both evaluated in the same $M$ metric. When $\kappa\Gamma < 2$, memory dissipation controls the quadratic term introduced by the field correction, giving the sufficient region in the centre of Fig. 1b. Since $\kappa \leq 1$, the uniform bound $\Gamma < 2$ covers the admissible spatial family. In practice, $\Gamma \leq 2 - \varepsilon$, with $0 < \varepsilon < 2$, leaves a positive margin. This constraint bounds the total readout gain while leaving the relative mode weights, decay times and spatial factors learnable. As illustrated by the storage schematic on the right, the joint storage of field and memory does not increase when the realized spatial and memory operators and the step size are fixed and forcing is zero. The storage definition and derivation are given in Methods and Supplementary Note 1.

Spatial operators that satisfy these structural conditions can be parameterized using a dedicated encoder or representations from existing backbones. In Fig. 1c, the Fourier neural operator (FNO), Laplace neural operator (LNO) and physics-informed neural operator (PINO) each supply a representation from which a separate $M$, $L$ and spatial resolvent are constructed, yielding RML-FNO, RML-LNO and RML-PINO, respectively. These implementations share the factor assembly and spatial solve, while using their own backbone representations and independently learned spatial factors.

## Context-conditioned operator construction and recurrent updates

Fig. 2 shows how the resolvent-memory framework in Fig. 1 advances the field by one step. Two controlled comparisons illustrate the effects of the spatial distribution of parameters and stored memory. In Fig. 2a, an encoder maps the physical context $K(x)$ and current field $u_n$ to shared features. The metric and spatial heads produce $A$ and $(C, w)$, respectively, to construct $M_\theta = A^* A + \varepsilon I$ and $L_B = G^* K_\theta(w) G + L_{\text{phys}}$, realizing $M$ and $L$ in Fig. 1. Here, $G = E_B C$ incorporates the prescribed boundary map $E_B$. With $\varepsilon > 0$, $K_\theta(w) \succcurlyeq 0$ and $L_{\text{phys}} \succcurlyeq 0$, $M_\theta$ is positive definite and $L_B$ is positive semidefinite, providing a metric for field changes and preserving spatial dissipation. With the factors fixed and $h > 0$, $M_\theta + hL_B$ is positive definite, so the spatial linear system has a unique provisional solution. The trained network computes the factors for each input, allowing the spatial response to vary while preserving these properties. The memory head also supplies nonnegative readout weights $\alpha_j$ ($\gamma_j$ in Fig. 1) and positive decay rates $\beta_j$.

These quantities drive the update in Fig. 2b. Solving $(M_\theta + hL_B)y = M_\theta u_n + hs$, where $s$ is the source, gives the provisional field $y$. The residual $r = u_n - y$ is computed once per step and shared by all memory modes. Each column of $Q_n$ stores the spatial field of one memory mode. The highlighted column combines retained history with the weighted current residual through $q_{j,n+1} = a_j q_{j,n} + (1 - a_j)r$, where $a_j = (1 + h\beta_j)^{-1}$ controls the fraction retained per step. The updated mode fields form the next memory state and are weighted by $\alpha_j$ to give the correction $d(x) = \sum_j \alpha_j q_{j,n+1}(x)$, yielding $u_{n+1} = u_n - d$. Both the current residual and stored mode fields determine this correction, and the updated field and memory propagate together.

To examine how spatial parameters affect the input to memory, Fig. 2c compares uniform and heterogeneous conductivity fields with equal mean $K$, at fixed current field and step size with $M_\theta = I$ and $s = 0$. The local patches link conductivity variations to edge conductances $g_{ij}$, which weight local differences in the provisional response through $r_i = h \sum_j g_{ij}(y_i - y_j)$. After each residual profile is normalized to a positive peak of one, the peaks lie at $x = 0.402$ and $x = 0.504$ for the uniform and heterogeneous cases, respectively. Thus, the parameter distribution changes the spatial pattern of the memory input even at equal mean conductivity. We then use the unnormalized residual from the heterogeneous case as a common input and hold the spatial solve fixed to isolate the effect of stored memory.

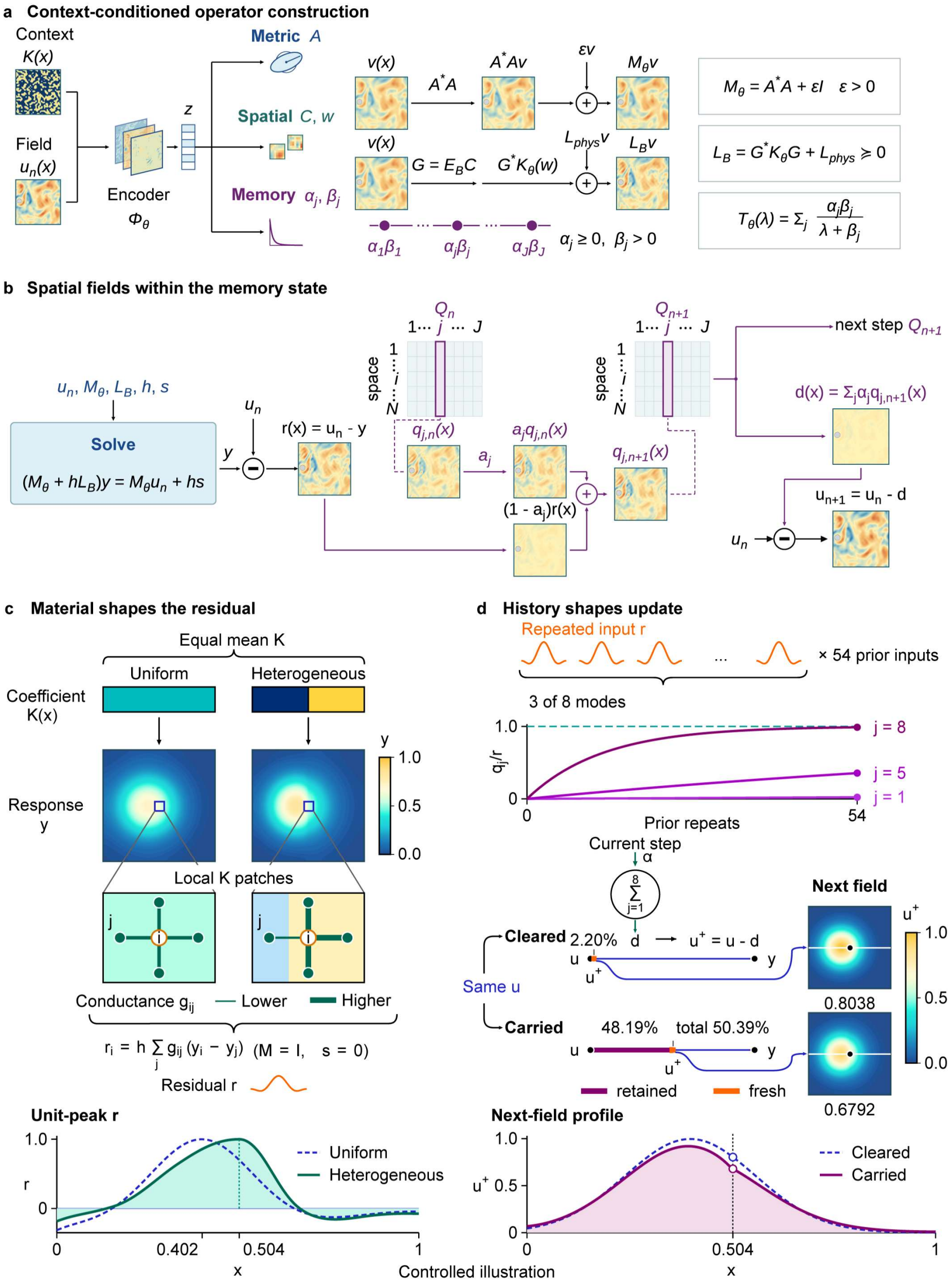

**Fig. 2 | Factor assembly, recurrent memory storage and controlled field updates.** **a,** Learned factor heads and operator actions on $v(x)$. Here $\varepsilon>0$, $K_\theta(w)$ and $L_{phys}$ are positive semidefinite, $E_B$ is the prescribed boundary map, $*$ the quadrature-weighted adjoint and $\lambda$ the Laplace variable. **b,** Columns of $Q_n$ store spatial mode fields for recurrence and readout. Fields in a-b are schematic. **c,** Equal-mean uniform and heterogeneous conductivities are compared at fixed field and step size, with $M_\theta = I$, $s = 0$. Edge thickness encodes $g_{ij}$; residual profiles have unit positive peak. **d,** Replaying the unnormalized heterogeneous residual from c for 54 prior inputs populates eight modes from zero memory. Three $q_j/r$ curves are shown; all modes enter readout. Cleared and carried branches share the current field, solve and mode parameters. Purple and orange denote retained and fresh fractions of $r$, respectively. Map numbers give black-marker values; white lines locate profiles. Here $u = u_n$ and $u^+ = u_{n+1}$.

In Fig. 2d, repeated inputs of this residual build memory from a zero initial state. The $q_j/r$ curves show different accumulation rates across modes. Before the current update, the two branches clear or retain their stored mode fields while sharing the current field, spatial solve, residual and mode parameters. All modes contribute to the readout. The current input contributes 2.20% of the residual in both branches. In the carried branch, stored history adds 48.19% of the residual, bringing the total correction to 50.39% of the residual. The field maps on the right and profiles below show next-field values of 0.8038 and 0.6792 at the marked location for cleared and carried memory, respectively. For this fixed residual, stored memory changes the magnitude of the correction and thus the next field.

## High-fidelity prediction for porous-media flow

Darcy flow is a canonical model for groundwater and subsurface energy applications, where heterogeneous permeability produces sharp variations in pressure gradients across material interfaces [39-44]. We therefore use high-contrast Darcy flow to test spatial admissibility under abrupt permeability changes, which increase interface sensitivity and local stiffness. For each coefficient context $c$, the pressure $p(\cdot; c)$ satisfies

$$-\nabla \cdot (K(\boldsymbol{x}; c)\nabla p(\boldsymbol{x}; c)) = f(\boldsymbol{x}), \qquad \boldsymbol{x} \in \Omega,$$

with benchmark-fixed boundary conditions. We measure heterogeneity by

$$\chi_c = \frac{P_{99}(K(\cdot; c))}{P_1(K(\cdot; c))},$$

where $P_q$ denotes the $q$th spatial percentile of $K$. The per-sample error is $\varepsilon = \frac{\|\hat{p} - p\|_2}{\|p\|_2}$.

Using common data partitions and paired test cases, we compare RML with five unmodified neural-operator baselines: DeepONet, FNO, PINO, WNO and LNO. We separately compare RML-FNO, RML-LNO and RML-PINO with their respective parent methods to distinguish the effect of the RML formulation from the choice of backbone.

Fig. 3a first defines the benchmark configuration. The schematic shows pressure-driven flow from the high-pressure boundary to the low-pressure boundary through a heterogeneous porous medium, while the permeability realization marks three regions of interest (ROIs 1-3) chosen to examine representative local interface configurations at different positions along the pressure drop, together with the transect at $y = 0.56$. Along this transect, repeated high-contrast jumps in $\log K$ coincide with changes in the pressure slope, making the local pressure response to coefficient contrast explicit. Fig. 3b shows the normalized high-fidelity pressure field used as the ground truth.

We next compare RML-based models with unmodified neural-operator and physics-informed baselines across the coefficient-contrast sweep. Fig. 3c reports the median and interquartile range of $\varepsilon$ at contrast ratios of 11, 16, 21, 26, 39 and 72. RML has the lowest median at every contrast and remains below 0.04 at the highest contrast, whereas the other methods lie at approximately 0.06-0.14. RML-FNO, RML-LNO and RML-PINO also remain below their respective parent models at all six contrast levels, indicating that the direction of improvement is consistent across backbones.

To localize these contrast-dependent differences, Fig. 3d compares the normalized predictions and pointwise absolute errors for the representative high-contrast realization. All methods recover the broad pressure gradient, but the unmodified operators exhibit larger localized errors near abrupt permeability transitions. RML and the RML variants reduce the magnitude and spatial extent of these deviations on the common logarithmic error scale from $10^{-5}$ to $10^{-1}$. The enlarged regions in Fig. 3e show the same behaviour locally. FNO exhibits pronounced deviations around the coefficient interfaces, whereas RML and the RML variants follow the reference pressure surfaces more closely on the same pressure and error scales. Together, Fig. 3d,e link the localized error patterns to the interface structure introduced in Fig. 3a rather than only to recovery of the global pressure gradient.

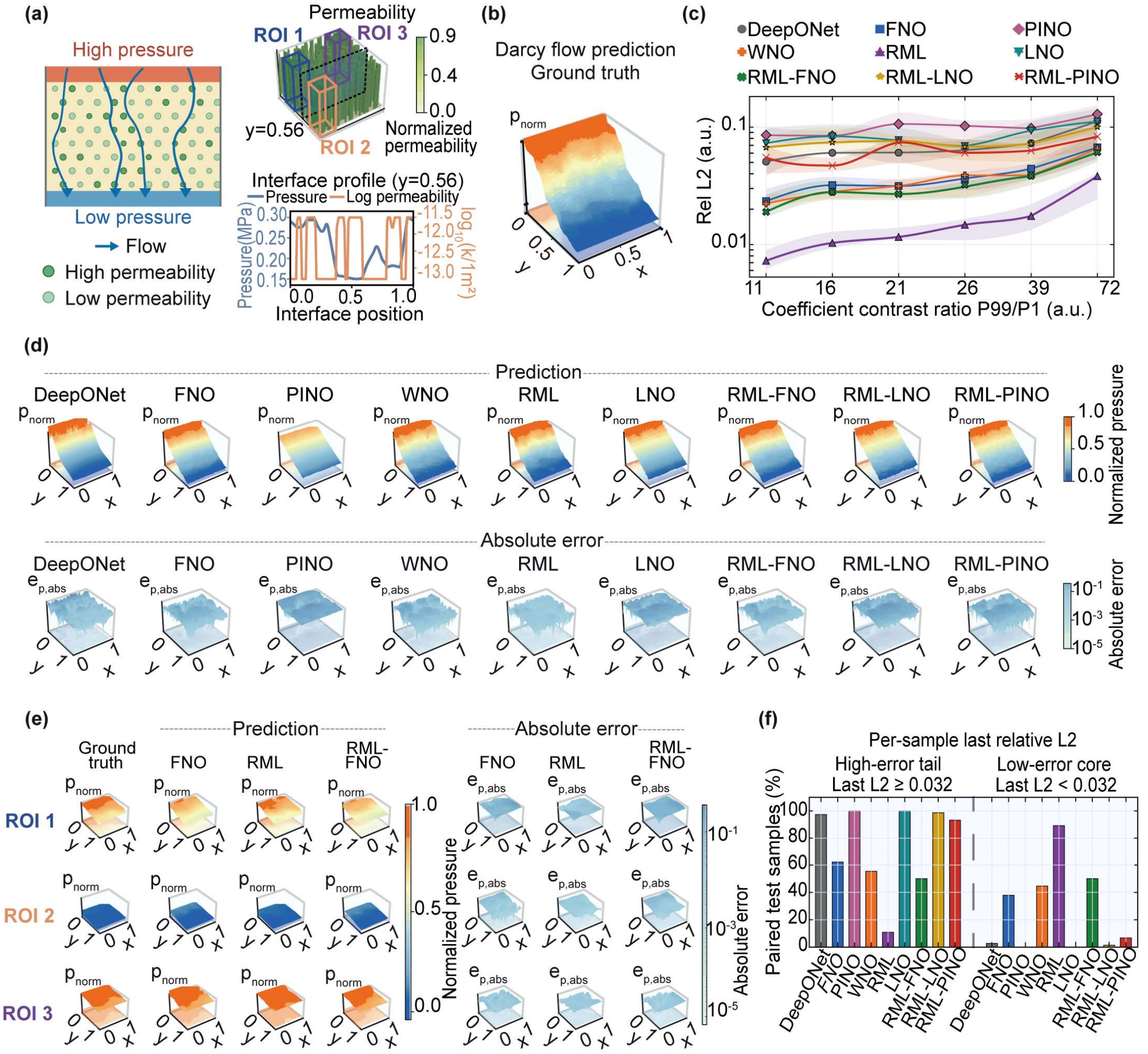

**Fig. 3 | High-fidelity pressure prediction for high-contrast Darcy flow.** **a,** Darcy-flow benchmark configuration. Left, schematic of pressure-driven flow from the high-pressure boundary to the low-pressure boundary through high- and low-permeability regions. Upper right, representative permeability realization with ROIs 1-3 and the transect at $y = 0.56$. Lower right, pressure and log $K$ profiles along the transect. **b,** Normalized high-fidelity pressure field used as the ground truth for the representative realization. **c,** Median per-sample final relative $L_2$ error for DeepONet, FNO, PINO, WNO, RML, LNO, RML-FNO, RML-LNO and RML-PINO. Markers connected by solid lines show the median, and shaded bands show the interquartile range across the paired test cases at each contrast. **d,** Normalized predictions and pointwise absolute errors from the nine methods for the representative high-contrast realization. **e,** Ground truth and local predictions within ROIs 1-3 for FNO, RML, and RML-FNO, together with their corresponding absolute errors on common scales. **f,** Fractions of paired test cases in the high-error tail ($\varepsilon \geq 0.032$) and low-error core ($\varepsilon < 0.032$).

Fig. 3f partitions the paired test cases using $\varepsilon = 0.032$ as the high-error threshold. WNO, whose wavelet representation is spatially localized and multiresolution, has the smallest high-error fraction among the unmodified baselines and is therefore the strongest comparator by this criterion. Nevertheless, only 10.8% of RML cases fall in the high-error tail, compared with 55.5% of WNO cases. Thus, relative to WNO, RML lowers the high-error tail fraction by 44.7 percentage points. Correspondingly, 89.2% of RML cases fall in the low-error core, compared with 44.5% of WNO cases. Taken together, the lowest contrast-wise medians and the sharply reduced high-error tail show that RML combines leading accuracy across the contrast range with more consistent performance across test cases.

## Long-horizon rollout accuracy on experimental FSI data

Fluid-solid interaction (FSI) governs flow-induced deformation and vibration in applications such as heart valves, flexible pipelines and offshore risers, where fluid motion and solid response exchange momentum across a moving interface [45,46]. We evaluate RML on the real-world FSI dataset from RealPDEBench, comprising two-component velocity fields measured at 500 frames $s^{-1}$ by time-resolved particle image velocimetry in a water-tunnel experiment with fixed upstream and transversely vibrating downstream cylinders [47]. For a no-slip, perfectly coupled interface, the schematic kinematic and traction conditions are

$$\mathbf{u}_f = \frac{\partial \mathbf{d}_s}{\partial t} \quad , \quad (\boldsymbol{\sigma}_f - \boldsymbol{\sigma}_s)\mathbf{n} = \mathbf{0} \quad \text{on} \quad \Gamma_{fs}(t).$$

Here $\mathbf{u}_f = (u, v)$ is the fluid velocity, $\mathbf{d}_s$ is the solid displacement and $\mathbf{n}$ is a unit normal to $\Gamma_{fs}(t)$, oriented consistently for both stress tensors. The two relations enforce velocity continuity and traction balance at the fluid-solid interface. Because the experimental observations contain only the fluid velocity, the 200 ms rollout is evaluated on the measured $u$ and $v$ fields. The rollout to t = 200 ms therefore tests recursive error accumulation in the fluid-side $u$ and $v$ fields.

At each rollout step, RML advances the two-component velocity state through a state-conditioned mass-form resolvent and passive temporal closure. For each admissible realization, the homogeneous resolvent is non-expansive in its learned mass metric, and the complete update satisfies a dissipative storage estimate. When the cross-step storage comparison holds, these stepwise estimates compose into a long-horizon storage bound, although approximation errors can still accumulate over the full rollout.

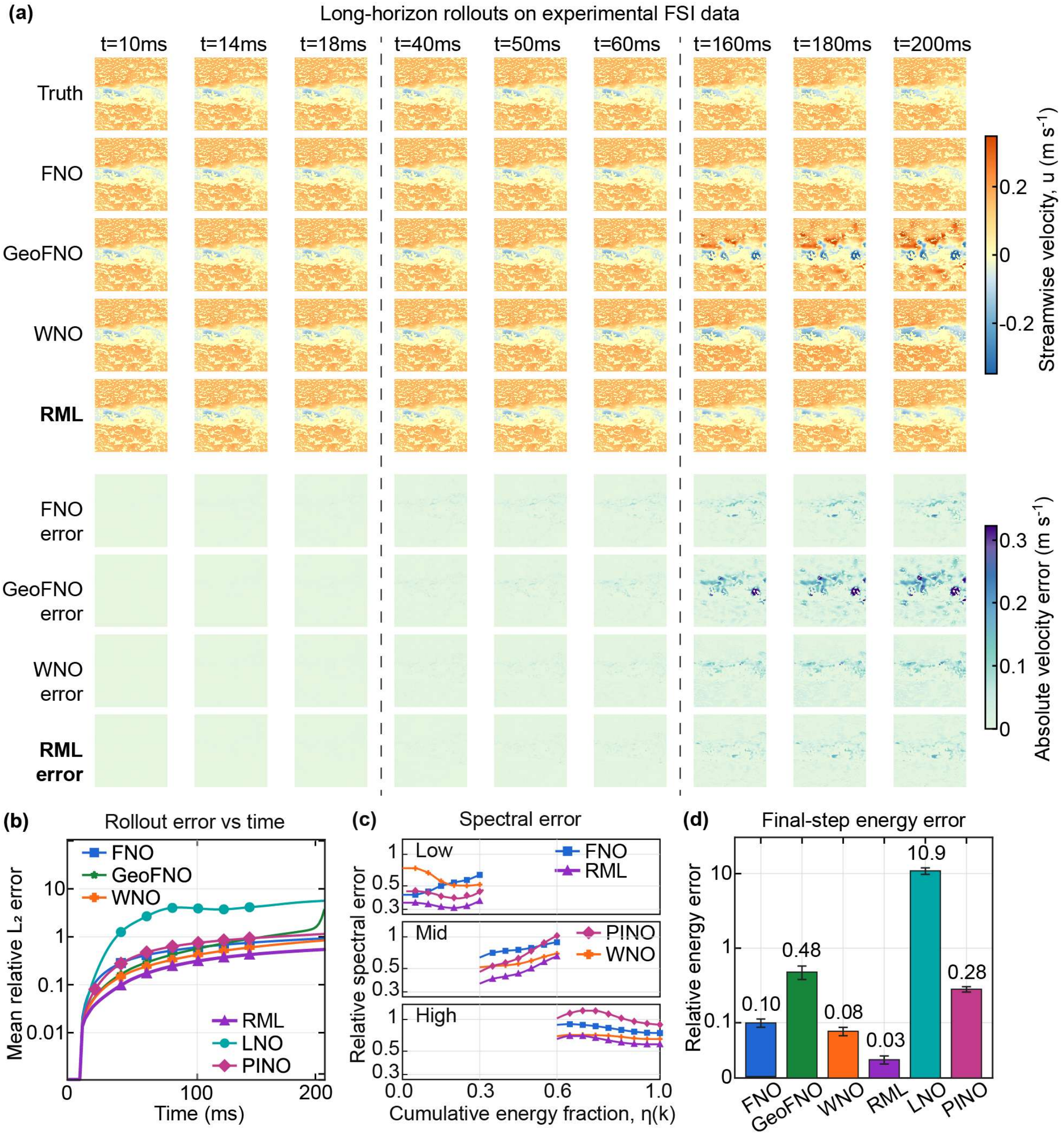

**Fig. 4 | Long-horizon velocity-field rollouts for experimental fluid-solid interaction data.** **a,** Ground-truth u, predictions from FNO, GeoFNO, WNO and RML, and the corresponding absolute errors at t = 10, 14, 18, 40, 50, 60, 160, 180 and 200 ms. Dashed lines separate early, intermediate and late times. **b,** Mean unified UV relative $L^2$ error as a function of target time across 120 paired rollout windows extending to 200 ms. Curves report method-wise means. **c,** Mean UV relative spectral $L^2$ error in the displayed low-, mid- and high-radial-mode ranges. **d,** Relative energy error at the final rollout time, t = 200 ms. Bars show method-wise means, and error bars give 95% confidence intervals across the same rollout windows. Values above the bars are the corresponding mean errors.

Fig. 4a organizes the snapshots at t = 10, 14 and 18 ms, t = 40, 50 and 60 ms, and t = 160, 180 and 200 ms into early, intermediate and late stages. All displayed methods recover the broad u pattern early, with weak errors. Discrepancies emerge along the central band at intermediate stages and broaden later, most strongly for GeoFNO, whereas RML retains smaller and more localized error regions [48]. The separation therefore arises mainly from late-horizon accumulation. GeoFNO’s geometry-aware specialization also underperforms standard FNO here, indicating that specialization alone does not guarantee lower rollout error under this protocol.

The time-resolved curves in Fig. 4b quantify this accumulation using unified UV error, the spatial relative $L^2$ error of the combined u and v fields across 120 paired rollout windows extending to 200 ms. The methods remain relatively close at early times but separate after approximately 40 ms. RML follows the lowest curve over most of the late interval, with WNO closest, whereas LNO and GeoFNO accumulate the largest errors toward t=200 ms.

Fig. 4c reveals a frequency-dependent ranking. RML remains in the lowest-error group across all three spectral ranges, whereas LNO and GeoFNO are omitted because their errors are substantially larger. The spectral results therefore indicate that RML’s rollout advantage is not confined to a single radial-mode range.

Whereas Fig. 4c resolves the rollout error by Fourier band, Fig. 4d evaluates a global quantity at the final rollout time. At t=200 ms, the relative energy errors are 0.03 for RML, 0.08 for WNO, 0.10 for FNO, 0.28 for PINO, 0.48 for GeoFNO and 10.9 for LNO. RML therefore reduces the error by 62.5% relative to WNO, the strongest baseline on this metric. Together with the late-time field errors in Fig. 4a,b and the band-resolved results in Fig. 4c, these measurements show that RML’s terminal prediction more closely reproduces both the reference field and its energy. These results connect RML’s stable long-horizon rollout to the generator-level dissipative and passive temporal closure that regulate energy evolution over repeated resolvent updates.

## Prediction accuracy across dynamical regimes in multi-material Navier-Stokes flow

Multi-material Navier-Stokes flows arise in interfacial transport and multiphase processes [49-59], where varying viscosity alters the relative roles of viscous diffusion and advection, shifting the flow among qualitatively distinct dynamical regimes rather than simply perturbing a scalar input [60-66]. We therefore evaluate vorticity rollouts over the parameter-regime plane spanned by viscosity $\nu$ and the measured effective Reynolds number $Re_{\mathrm{eff}}$ (Fig. 5a). To evaluate performance across dynamical regimes, we group the sampled conditions using $Re_{\mathrm{eff}}$ cutoffs of 250, 750 and 1,200 into four dataset-specific ranges: diffusive-laminar, coherent-advection, transitional and turbulent-forced. The training sets comprise only coherent-advection conditions, whereas the other three regimes are used to evaluate transfer without retraining. At rollout time $t$, we report the relative vorticity error

$$\varepsilon(t) = \frac{\|\widehat{\omega}(t) - \omega(t)\|_2}{\|\omega(t)\|_2}$$

Fig. 5b shows a representative in-distribution prediction at early, middle and late steps. RML retains the locations, signs and amplitudes of the principal vorticity structures as the field evolves. Its relative $L^2$-errors at $t = 2.5$ s, 15 s and 27.5 s are 0.015, 0.063 and 0.076, respectively, compared with 0.217, 0.785 and 0.773 for FNO. These results show that the lower RML error persists throughout the rollout. FNO attenuates the alternating vorticity extrema from the early step and loses most reference variation thereafter, whereas RML retains the evolving field.

Fig. 5c evaluates an unseen diffusive-laminar trajectory outside the coherent-advection training regime. Without retraining, RML gives relative $L^2$-errors of 0.016, 0.093 and 0.122 at t=2.5, 15 and 27.5s, whereas FNO reaches 0.111, 1.134 and 1.541. The corresponding FNO-to-RML error ratios are 6.9, 12.2 and 12.6, so the separation widens over the rollout. From the middle step onward, FNO’s relative error exceeds 1.0, and its field-level predictions are no longer quantitatively useful. RML instead retains the signed spatial structure with a 12.2% late-step error. These representative cases therefore show that RML transfers effectively to an unseen dynamical regime while retaining high predictive accuracy.

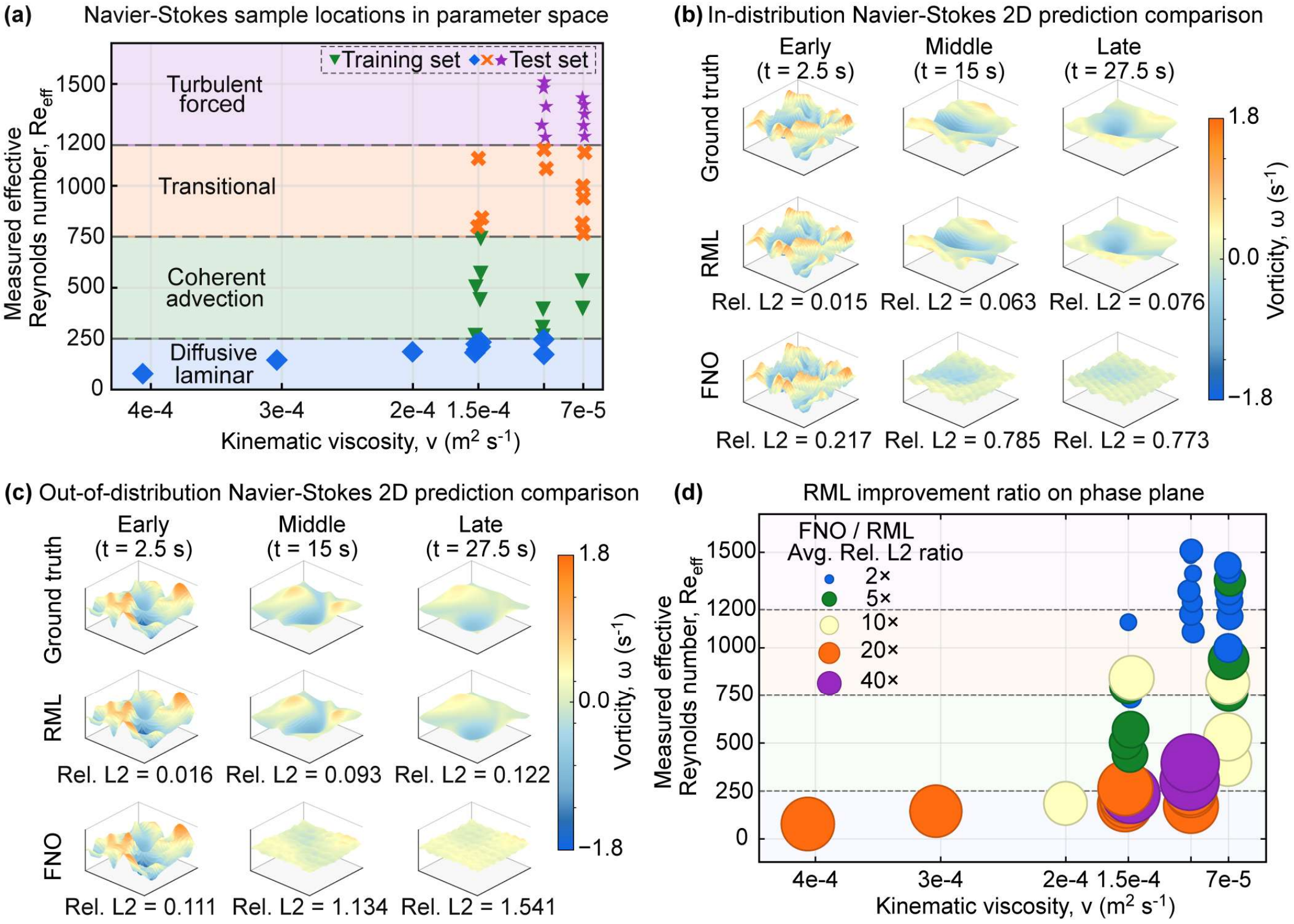

**Fig. 5 | Prediction accuracy across parameter regimes in multi-material Navier-Stokes flow.** **a,** Sample locations in the $(\nu, Re_{\mathrm{eff}})$ plane. Green inverted triangles mark coherent-advection training conditions, whereas blue diamonds, orange crosses and purple stars mark diffusive-laminar, transitional and turbulent-forced evaluation conditions, respectively. Background colours and dashed lines delimit the four regimes at $Re_{\mathrm{eff}} = 250, 750$ and 1,200. **b,** Ground-truth, RML and FNO vorticity fields for a representative in-distribution rollout at $t = 2.5$s, 15s and 27.5s. Values below each prediction are relative $L^2$-errors. **c,** Corresponding fields and errors at the same three times for a representative out-of-distribution rollout in the diffusive-laminar regime. The row order is ground truth, RML and FNO. The common vorticity colour scale in b and c spans $-1.8$ to 1.8. **d,** FNO-to-RML mean relative $L_2$ error ratio $R$ across the sampled parameter-regime plane. Bubble area and colour encode the indicated ratio bins.

Fig. 5d aggregates the comparison over the sampled viscosity-effective-Reynolds-number plane. For each displayed parameter pair, we compute

$$R(\nu, Re_{\text{eff}}) = \frac{\bar{\varepsilon}_{\text{FNO}}}{\bar{\varepsilon}_{\text{RML}}}$$

where $\bar{\varepsilon}$ is the mean relative $L_2$ error over the evaluated rollout. Thus, $R>1$ indicates lower error for RML. Bubble area and color encode the indicated $\times 2 \sim \times 40$ improvement ranges. Across all four regimes, RML achieves the lowest mean rollout error among the evaluated models. Fig. 5d uses FNO as a representative unmodified solution-map operator to display the pointwise margin. The advantage is already evident within the coherent-advection training regime and becomes more pronounced across the three held-out regimes. This widening margin is consistent with the larger departure of the viscous-diffusive, advective and forcing balance from that represented during training. Under these regime shifts, the unmodified operators exhibit substantially greater rollout-error growth, whereas RML retains low absolute error without retraining. Taken together, these results show that RML maintains the highest accuracy across the sampled parameter plane and enlarges its advantage while preserving strong predictive performance in regimes absent from training.

## Discussion

Across the primary evaluations, RML showed its clearest advantages when direct solution-map models encountered heterogeneous coefficients, long-horizon rollout or a physical regime absent from training. These settings do not share a single numerical failure mechanism. Heterogeneous coefficients test spatial transmission across interfaces, long rollouts expose temporal error accumulation, and regime changes test whether the learned evolution remains appropriate as governing balances shift. Their common feature is that accurate interpolation of sampled solutions or trajectories does not ensure that fitted maps arise from a coherent response realization. The results therefore support an interpretation in terms of the learned response structure while leaving the specific mechanisms distinct.

The supporting analyses address different parts of this interpretation. Generator diagnostics track the adaptation of the spatial metric, spatial operator and memory timescales during training. RML’s spatial generator-resolvent construction is also applied to FNO, LNO and PINO. The paired comparisons, with their realized training budgets reported, support portability of this spatial construction across these backbones. Supplementary experiments extend the empirical scope to acoustic-elastic interface transmission, sustained Kolmogorov forcing, unforced obstacle flow and radial shallow-water waves (see Supplementary Notes 5-8).

The benefits of RML depend on choosing spatial generators and memory responses whose coupled behavior reflects the governing balances of the target system. Overly restrictive conditions can exclude valid dynamics and introduce approximation bias. A key open question is how to learn these coupled responses when the governing equations are unavailable and only observational data are accessible. In this setting, similar observed trajectories may be explained by different combinations of spatial propagation and temporal memory. Inferring their interaction therefore requires separating intrinsic dynamics from external forcing, boundary exchange, hidden variables and measurement noise. Repeated observations across regimes may also reveal which properties of the spatial response, memory and their coupling are invariant and which must remain context dependent. This setting requires methods for inferring spatial residual gain and memory dissipation from data, quantifying uncertainty over non-identifiable response realizations and establishing compatibility conditions between data-only regions and neighboring regions with known physics. Developing such methods would extend RML to heterogeneous systems whose governing laws are only partially known.

# Methods

## Stability of the coupled resolvent-memory update

RML learns a coupled response realization in which a spatial resolvent supplies the residual driving temporal memory, and the memory output determines the field increment (Figs. 1a and 2b). Consider one update after its realized factors, boundary specification $B$ and time increment $h > 0$ have been fixed. Let $H_B$ denote the corresponding discretized state space, and let the assembled metric and dissipative spatial operator satisfy

$$M = M^* \succcurlyeq m_0 I, \quad L = L^* \succcurlyeq 0, \tag{1}$$

where $M^*$ denotes the adjoint under the discrete spatial inner product and $m_0 > 0$. Here $M$ and $L$ denote $M_\theta$ and $L_B$ in Fig. 2a, with the realized inputs suppressed. Define the spatial resolvent and its residual operator as

$$J_h = (M + hL)^{-1}M, \quad P_h = I - J_h. \tag{2}$$

Under the $M$-weighted inner product $\langle v, w \rangle_M = \langle v, Mw \rangle$, $J_h$ and $P_h$ are self-adjoint and

$$0 \preccurlyeq P_h \preccurlyeq \kappa_h I, \quad \kappa_h = \|P_h\|_M \leq 1. \tag{3}$$

Accordingly, perturbations evaluated through the same realized generator satisfy $\|J_h(u - v)\|_M \leq \|u - v\|_M$.

An eigenvalue $\lambda \geq 0$ of $M^{-1/2}LM^{-1/2}$ maps to the residual eigenvalue $h\lambda/(1 + h\lambda)$. The bound in equation (3) therefore covers spatial generators with different spectra.

With source $s_{n+1}$, the provisional state is obtained from

$$(M + hL)y_{n+1} = Mu_n + hs_{n+1}. \tag{4}$$

Writing

$$e_n = h(M + hL)^{-1}s_{n+1}, \quad r_n = u_n - y_{n+1} = P_h u_n - e_n \tag{5}$$

separates the dissipative resolvent residual $P_h u_n$ from the forcing contribution $e_n$.

Let $\xi_n$ collect the temporal-memory variables. The discrete temporal realization receives $r_n$, produces a filtered correction $d_n$, and updates the physical state according to

$$(\xi_{n+1}, d_n) = \mathfrak{T}_{\theta,h}(\xi_n, r_n), \quad u_{n+1} = u_n - d_n. \tag{6}$$

The temporal realization uses the same $M$-weighted inner product as the spatial residual. It is parameterized so that a non-negative quadratic storage function $S_h$ and a constant $\nu_h > \kappa_h/2$ satisfy

$$S_h(\xi_{n+1}) - S_h(\xi_n) \leq \langle r_n, d_n \rangle_M - \nu_h \|d_n\|_M^2. \tag{7}$$

Define

$$\mathcal{E}_n = \frac{1}{2} \langle u_n, P_h u_n \rangle_M + S_h(\xi_n), \tag{8}$$

and $\eta_h = \nu_h - \kappa_h/2 > 0$. In the absence of forcing, the complete state-memory update satisfies

$$\mathcal{E}_{n+1} + \eta_h \|u_{n+1} - u_n\|_M^2 \leq \mathcal{E}_n. \tag{9}$$

Consequently, $N$ repeated applications of the same admissible realization satisfy

$$\mathcal{E}_N + \eta_h \sum_{n=0}^{N-1} \| u_{n+1} - u_n \|_M^2 \leq \mathcal{E}_0. \tag{10}$$

For non-zero forcing,

$$\begin{aligned} \mathcal{E}_N + \frac{\eta_h}{2} \sum_{n=0}^{N-1} \| u_{n+1} - u_n \|_M^2 \leq{} & \mathcal{E}_0 \\ & + \frac{1}{2\eta_h} \sum_{n=0}^{N-1} \| e_n \|_M^2, \end{aligned} \tag{11}$$

Where,

$$\|e_n\|_M \leq h \|s_{n+1}\|_{M^{-1}}. \tag{12}$$

Indeed, using $u_{n+1} = u_n - d_n$, $P_h u_n = r_n + e_n$, equation (3) and the temporal storage inequality (7),

$$\begin{aligned} \mathcal{E}_{n+1} - \mathcal{E}_n &= -\langle P_h u_n, d_n \rangle_M + \frac{1}{2} \langle d_n, P_h d_n \rangle_M \\ &\quad + S_h(\xi_{n+1}) - S_h(\xi_n) \\ &\leq -\left( \nu_h - \frac{\kappa_h}{2} \right) \|d_n\|_M^2 - \langle e_n, d_n \rangle_M. \end{aligned} \tag{13}$$

The spatial contribution $-\langle r_n, d_n \rangle_M$ cancels the memory supply $\langle r_n, d_n \rangle_M$. This cancellation follows from feeding the resolvent residual into memory and using its readout as the field increment; the remaining dissipation is determined by $\nu_h - \kappa_h/2$.

Setting $e_n = 0$ gives equation (9), and summing gives equation (10). For non-zero forcing, Young's inequality gives

$$-\langle e_n, d_n \rangle_M \leq \frac{\eta_h}{2} \|d_n\|_M^2 + \frac{1}{2\eta_h} \|e_n\|_M^2,$$

which yields equation (11). The non-expansiveness of $(M+hL)^{-1}M$ gives equation (12).

During an autoregressive rollout, the current state and physical context generate a sequence $\left(M_n, L_n, \mathfrak{T}_{\theta,h_n}\right)$. For each step, define

$$\mathcal{E}^{[n]}(u,\xi) = \frac{1}{2}\langle u, P_n u\rangle_{M_n} + S_{n,h_n}(\xi), \quad \eta_n = \nu_n - \frac{\kappa_n}{2} > 0.$$

Assume that successive storage functionals are represented on common augmented-state coordinates and share a common invariant null space. Denote its complementary dissipative augmented-state space by $\mathcal{Z}_B^{\mathrm{d}}$, and suppose that, for some $\mu_n \geq 1$,

$$\begin{aligned} \mathcal{E}^{[n+1]}(u,\xi) \leq \mu_n \mathcal{E}^{[n]}(u,\xi), \\ \text{for all } (u,\xi) \in \mathcal{Z}_B^{\mathrm{d}}. \end{aligned} \tag{13a}$$

Let $C_0 = 1$ and $C_n = \prod_{j=0}^{n-1} \mu_j$. Applying equation (13) at each generated context and using equation (13a) between consecutive updates gives

$$\begin{aligned} \frac{\mathcal{E}^{[N]}(u_N,\xi_N)}{C_N} + \sum_{n=0}^{N-1} \frac{\eta_n}{2C_n} \|u_{n+1} - u_n\|_{M_n}^2 &\leq \mathcal{E}^{[0]}(u_0,\xi_0) \\ &+ \sum_{n=0}^{N-1} \frac{\|e_n\|_{M_n}^2}{2\eta_n C_n}. \end{aligned} \tag{13b}$$

A common storage function gives $\mu_n = 1$. More generally, if $\mu_n \leq \exp(\gamma h_n)$, then $C_N \leq \exp(\gamma t_N)$, and equation (13b) controls terminal storage and accumulated increments over the physical interval $t_N = \sum_{n=0}^{N-1} h_n$. With zero forcing, the same estimate applies to perturbations propagated through a common sequence of realized generators.

For the real Stieltjes memory in Figs. 1a and 2, we use normalized modes:

$$T_\theta(\lambda) = \sum_{j=1}^{J} \frac{\alpha_j \beta_j}{\lambda + \beta_j}, \quad \alpha_j \geq 0, \; \beta_j > 0. \tag{14}$$

Here $\lambda$ is the Laplace variable, $\alpha_j$ is the non-negative readout weight and $\beta_j$ is the decay rate; the pole residue is $\alpha_j \beta_j$. Thus $\alpha_j$ corresponds to the readout weight $\gamma_j$ in Fig. 1. Backward Euler discretization of $\dot{q}_j = \beta_j(r - q_j)$ gives

$$\begin{aligned} q_{j,n+1} &= a_j q_{j,n} + (1 - a_j) r_n, \quad a_j = (1 + h\beta_j)^{-1}, \\ d_n &= \sum_j \alpha_j \, q_{j,n+1}. \end{aligned} \tag{14a}$$

For $\xi_n = (q_{1,n}, \ldots, q_{J,n})$, take the memory storage to be

$$S_h(\xi_n) = \frac{1}{2} \sum_{j=1}^{J} \frac{\alpha_j a_j}{1 - a_j} \|q_{j,n}\|_M^2. \tag{14b}$$

For $\Gamma_\theta > 0$, the mode recurrence and weighted Cauchy-Schwarz inequality give $S_h(\xi_{n+1}) - S_h(\xi_n) \leq \langle r_n, d_n\rangle_M - \Gamma_\theta^{-1} \|d_n\|_M^2$, so equation (7) holds with $\nu_h = \Gamma_\theta^{-1}$. When all readout weights vanish, $d_n = 0$ and the field update is the identity.

$$\Gamma_\theta \kappa_h < 2, \quad \Gamma_\theta = \sum_{j=1}^{J} \alpha_j. \tag{15}$$

For $\Gamma_\theta > 0$, a sufficient coupling condition is equation (15). Because $\kappa_h \leq 1$, the normalization

$$\Gamma_\theta \leq 2 - \varepsilon_T, \tag{16}$$

with $0 < \varepsilon_T < 2$, is sufficient across the spatial family. This bound leaves the spatial factors, memory weights and decay rates learnable: their changes alter the realized operators and storage, while the same gain constraint enforces equation (7) for each fixed realization. For complex-conjugate poles, the real state-space realization is parameterized to satisfy equation (7) through the corresponding discrete Kalman-Yakubovich-Popov inequality. The state-space matrices and linear matrix inequality are given in Supplementary Notes 1-3.

If $L \succcurlyeq \ell M$ with $\ell > 0$, then $P_h \succcurlyeq h\ell(1 + h\ell)^{-1}I$, and $\mathcal{E}_n$ controls the full $M$-norm of the state. When $L$ contains a conserved nullspace, the spatial storage controls the dissipative subspace. For a fixed realization under zero forcing, the nullspace component is preserved when the initial memory lies in this dissipative subspace. Because $u_n$ and $y_{n+1}$ satisfy the same affine boundary specification, $r_n$ belongs to the corresponding homogeneous boundary space. Constraining the temporal realization to this space gives $u_{n+1} \in H_B$.

## Numerical implementation and training of RML

The continuous generator construction is evaluated on the spatial discretization associated with each dataset. Let $V_h$ denote the corresponding discrete state space and let $W_h$ contain its quadrature weights. All adjoints appearing in the generator factorization are discrete adjoints under

$$\langle v, w \rangle_h = v^* W_h w. \tag{17}$$

The adjoints in Fig. 2a are evaluated with these quadrature weights. For non-homogeneous boundary conditions, the state is written as

$$u_h = u_{B,h} + E_{B,h}\tilde{u}_h, \tag{18}$$

where $u_{B,h}$ is a prescribed boundary lift and $E_{B,h}$ maps unconstrained degrees of freedom into the homogeneous boundary-compatible subspace.

At rollout step $n$, the encoder maps the physical context $c_{n,h}$, containing coefficient fields, geometry or regime variables, together with the current state to shared features. The reference implementation uses a DNN encoder with metric, spatial and memory factor heads. The metric and spatial heads supply $A, C, w$, forming $M_\theta = A^*A + \epsilon I$ and $L_B = G^*K_\theta(w)G + L_{\text{phys}}$, with $G = E_BC$, $\epsilon > 0$, $K_\theta(w) \succcurlyeq 0$ and $L_{\text{phys}} \succcurlyeq 0$. The trained weights are shared across inputs; the factors are evaluated for each input. The memory head supplies the temporal parameters, while the mode states retain earlier residuals. The source enters the right-hand side of equation (4), and the time increment enters both the resolvent and temporal discretization. Experiment-specific context fields are listed in Supplementary Tables S1-S4.

The numerical realization of the provisional update is experiment specific and is reported in Supplementary Tables S1-S4. For the steady Darcy RML-FNO, RML-LNO and RML-PINO comparisons, the spatial solve is performed in the boundary-compatible reduced coordinates of equation (18). Let

$$A_B = M_B + \tau L_B, \quad D = \mathrm{diag}(A_B), \quad H = D^{-1/2} A_B D^{-1/2},$$

where $M_B \succ 0$, $L_B \succcurlyeq 0$, the mass floor is $m_0 = 0.1$, and the resolvent strength satisfies $0 < \tau \leq 0.25$. Starting from $y^{(0)} = 0$, four weighted-Jacobi stages are applied:

$$y^{(j+1)} = y^{(j)} + \omega_J D^{-1}(b - A_B y^{(j)}), \quad j = 0,1,2,3. \tag{18a}$$

For these Darcy adapters, $M_B = \mathrm{diag}(m_i)$, and $L_B$ is the symmetric graph-Laplacian assembled from non-negative learned edge weights. Boundary elimination retains the incident-edge contribution on the diagonal. Consequently,

$$\begin{gathered} (A_B)_{ii} = m_i + \tau \sum_{j \sim i} w_{ij}, \quad (A_B)_{ij} = -\tau w_{ij}, \\ m_i \geq m_0 > 0, \quad w_{ij} \geq 0. \end{gathered} \tag{18b}$$

Hence $A_B$ is a symmetric strictly diagonally dominant $M$-matrix. The matrix $D^{-1}A_B$, which is similar to $H$, has Gershgorin intervals contained in $(0, 2)$. The weighted-Jacobi relaxation $0 < \omega_J \leq 1$ therefore satisfies $0 < \omega_J \lambda < 2$ for every $\lambda \in \sigma(H)$.

The resulting linear map $y^{(4)} = R_4 b$ is

$$R_4 = D^{-1/2} g_4(H) D^{-1/2}, \quad g_4(\lambda) = \frac{1-(1-\omega_J \lambda)^4}{\lambda}. \tag{18c}$$

The spectral interval above gives $0 < g_4(\lambda) \leq \lambda^{-1}$ on the spectrum of $H$, and hence

$$0 \prec R_4 \preccurlyeq A_B^{-1}. \tag{18d}$$

Define the finite-stage spatial operator

$$L_{B,4} = \frac{R_4^{-1} - M_B}{\tau}. \tag{18e}$$

It follows from equation (18d) that

$$L_{B,4} \succcurlyeq L_B \succcurlyeq 0, \quad R_4 = (M_B + \tau L_{B,4})^{-1}. \tag{18f}$$

Thus $J_{B,4} = R_4 M_B$ is the homogeneous state resolvent of an admissible finite-stage spatial operator, and $R_4 b$ is its corresponding forced realization. Boundary restoration through equation (18) gives the affine boundary-compatible physical output. The same four stages are used during training and inference, while no tolerance-based stopping rule is used, gradients are propagated through all four stages, and the frozen parent is excluded from gradient computation.

Using residual-driven memory coordinates, the general temporal transfer function is converted into a real discrete state-space realization,

$$\begin{aligned} \xi_{n+1} &= A_{\theta,h} \xi_n + B_{\theta,h} r_n, \\ d_n &= C_{\theta,h} \xi_n + D_{\theta,h} r_n. \end{aligned} \tag{19}$$

where complex poles occur in conjugate pairs. The matrices are obtained using a passivity-preserving discretization, and the discrete realization is constrained by equation (7). For the real Stieltjes case, this state-space form implements the normalized-mode recurrence in equation (14a). Temporal states are initialized using a learned initializer at the beginning of each independent trajectory and are propagated without resetting during the rollout. Full recurrence equations and the treatment of steady problems are provided in Supplementary Notes 1-3.

The prescribed comparisons in Fig. 2c,d separate the spatial and stored-memory contributions under zero forcing. In Fig. 2c, uniform and interface conductivities set the edge conductances while the current field, metric and step size are held fixed. In Fig. 2d, the current field, interface solve and mode parameters are fixed; old modes are either carried or cleared immediately before the update. Both cases process the current residual through the same recurrence.

Dynamic models are trained autoregressively over a horizon $N_{\mathrm{tr}}$. The supervised objective is

$$\mathcal{L}_{\mathrm{data}}(\theta) = \frac{\sum_{n=1}^{N_{\mathrm{tr}}} \omega_n \ell(\hat{u}_{n,h}, u_{n,h})}{\sum_{n=1}^{N_{\mathrm{tr}}} \omega_n}. \tag{20}$$

where $\ell$ is the channel-normalized field loss and $\omega_n$ are rollout weights. Channel normalization is computed from the training partition only. Except for the prescribed initialization window, predicted states are fed back into the next update and reference states are not injected within a rollout. The temporal states are differentiated together with the physical trajectory.

Coercivity, spatial non-negativity, temporal firm passivity and boundary compatibility are imposed by construction. The supervised objective fits the predicted fields within this parameterized family. Parameters are optimized with AdamW. The checkpoint minimizing the prespecified validation rollout metric is selected once and evaluated on the test partition without adaptation.

## Backbone implementations and matched comparisons

In the steady Darcy comparisons, RML-FNO, RML-LNO and RML-PINO use the same spatial generator-resolvent construction (Fig. 1c), with independently trained RML modules and no shared learned parameters. For backbone $k$, the selected parent checkpoint is frozen and supplies the backbone-derived field $h_k(c)$. The RML factor heads map $h_k(c)$ to the constrained spatial components $M_{B,k}$ and $L_{B,k}$. The current or prescribed input state and source form the reduced right-hand side $b_{B,k}$ as in equation (4), and the prediction is

$$y_{B,k}^{(4)} = R_{4,k} b_{B,k}, \quad u_{\mathrm{RML}}^{(k)} = u_{B,h} + E_{B,h} y_{B,k}^{(4)}.$$

By equations (18e,f), this is the forced realization of the realized admissible finite-stage operator. The residual-correction parameterization used by the Darcy modules is evaluated within this reduced resolver. Its boundary-restored output is the physical prediction used for loss evaluation and inference.

RML-FNO uses the Fourier representation derived from the selected frozen FNO checkpoint, including its lifting layer, Fourier layers, retained spectral modes and pointwise nonlinearities. RML-LNO analogously uses the Laplace-domain representation derived from the selected frozen LNO checkpoint. In each case, the backbone-derived field conditions the generator-factor heads. RML-PINO uses the operator trunk of a parent PINO. The parent PINO is trained with a supervised objective augmented by a Darcy-residual term, activated after a 20-epoch warm-up,

$$\mathcal{L} = \mathcal{L}_{\mathrm{data}} + \lambda_{\mathrm{PDE}}\mathcal{L}_{\mathrm{PDE}} + \lambda_{\mathrm{BC}}\mathcal{L}_{\mathrm{BC}}. \tag{21}$$

The selected PINO checkpoint is then frozen in RML-PINO, whereas the trainable RML module is optimized without an additional physics-residual term. More detailed configurations are given in Supplementary Notes 1-3 and Tables S1-S4.

Each parent-RML pair uses common data partitions, batch construction, numerical precision, optimizer family and checkpoint criterion. Hyperparameter searches use equal numbers of configurations over the prespecified ranges. Realized optimizer updates, training GPU-hours and one-step inference times are reported separately in Supplementary Table S3.

For the regime-transfer experiments, validation-selected checkpoints are evaluated in held-out regimes without recalibration or regime-specific post-processing. Statistical summaries use complete realizations or rollout windows rather than treating pixels or time frames as independent replicates. Task-specific test-set sample counts are reported in Supplementary Notes 4-8 and Tables S1-S4.

## Data availability

The source data have been deposited in the Springer Nature figshare repository at https://doi.org/10.6084/m9.figshare.33145580. At the time of submission, these data are privately accessible to editors and reviewers through the manuscript submission system and will be made publicly available upon publication under the CC BY 4.0 license. The experimental fluid-structure interaction data used in this study were obtained from RealPDEBench and are publicly available at https://huggingface.co/datasets/AI4Science-WestlakeU/RealPDEBench.

## Code availability

The source code implementing resolvent-memory learning (RML), including the model implementations, dataset schemas and adapters, data-processing utilities, experiment configurations, and training and evaluation tools, is publicly available via GitHub at https://github.com/Zhang-s-Group/RML under the MIT License.

## Acknowledgements

This work was supported by the National Key Research and Development Program of China (Grant No. 2024YFE0203400), the National Natural Science Foundation of China (Grant Nos. 62304017, T2394475, and W2611089), and the Research Funding of Hangzhou International Innovation Institute of Beihang University (Grant No. 2024KQ081).

## Author contributions

W.S.Z., Y.Z. and Z.Z.Z. supervised the project. Z.Z.Z. conceived the study and designed the machine-learning framework. X.A.Z., F.L.Z. and Z.Z.Z. generated and curated the numerical simulation data. X.A.Z., F.L.Z. and Z.Z.Z. trained and optimized the models. X.A.Z., Z.T.C., F.L.Z., Y.S., Y.Z.X., M.T.C. and Z.Z.Z. developed, debugged and validated the software. Z.Z.Z. performed the physics-based analyses with the help of P.W., Y.Z. and W.S.Z. Z.Z.Z. performed the formal mathematical analysis and the theoretical analysis of the machine-learning framework with input from P.W., Y.Z. and W.S.Z. Z.Z.Z., X.A.Z., F.L.Z., Z.T.C. and Y.Z. wrote the original draft. All authors discussed the results and reviewed and edited the manuscript.

## Competing interests

The authors declare no competing interests.